%% file: main.tex
\documentclass[10pt,twocolumn,letterpaper]{article}
\usepackage[pagenumbers]{wacv}
\input{preamble}
\definecolor{wacvblue}{rgb}{0.21,0.49,0.74}
\usepackage[pagebackref,breaklinks,colorlinks,allcolors=wacvblue]{hyperref}
\def\confName{WACV}
\def\confYear{2027}

\title{Order Sensitivity in Multiview Diffusion Models for Set-Novel View Synthesis}

\author{Akash Malhotra$^{1,2}$ \qquad Nac\'era Seghouani$^{1}$ \qquad Christophe Blaya$^{2}$\\
$^{1}$LISN, Universit\'e Paris-Saclay, CNRS, Orsay, France\\ $^{2}$Amadeus, Sophia-Antipolis, France\\
{\tt\small akash.malhotra@lisn.fr}}

\begin{document}
\maketitle
\input{sec/0_abstract}
\input{sec/1_intro}
\input{sec/2_related}
\input{sec/3_problem}
\input{sec/4_protocol}
\input{sec/5_results}

\input{sec/6_discussion}
\input{sec/7_limitations_conclusion}
{
    \small
    \bibliographystyle{ieeenat_fullname}
    \bibliography{main}
}
\clearpage
\appendix
\onecolumn
\raggedbottom
\section*{Supplementary material}
\input{sec/8_supplementary}

\end{document}

%% file: preamble.tex
\usepackage{booktabs}
\usepackage{multirow}
\usepackage{amsmath}
\usepackage{amssymb}
\usepackage{xcolor}
\usepackage{algorithm}
\usepackage{algorithmic}
\usepackage{placeins}
\usepackage{graphicx}



%% file: sec/0_abstract.tex
\begin{abstract}
From a few photographs of a scene, generative models can now render views from unobserved viewpoints. In set novel-view synthesis, the input views have no natural order, and the output should, in principle, not depend on the order in which they are presented. Yet the models most widely used for the task process their input views as a sequence. We show that the ordering of the input views and target poses in the model's context alone changes visual fidelity by as much as the differences reported between competing methods. Across different architectures evaluated under a single protocol, this sensitivity appears in models that anchor their camera-pose representation to a designated reference view, and is largely absent in models that do not. Unlike the model or the training dataset, the ordering is a choice available at inference time. A training-free reordering, computed from the camera poses alone, improves the fidelity of the rendered views, and the improvement persists when the views are distilled into a 3D Gaussian Splatting reconstruction. For sequence-based models, a benchmark score therefore reflects both the context ordering and the model itself. In this paper, we characterize this dependence across five architectures, relate it to the representation of camera poses, and show how the choice of ordering can yield a fidelity gain without additional model evaluations.
\end{abstract}

%% file: sec/1_intro.tex
\section{Introduction}
\label{sec:intro}

\begin{figure*}[t!]
\centering
\includegraphics[width=\textwidth]{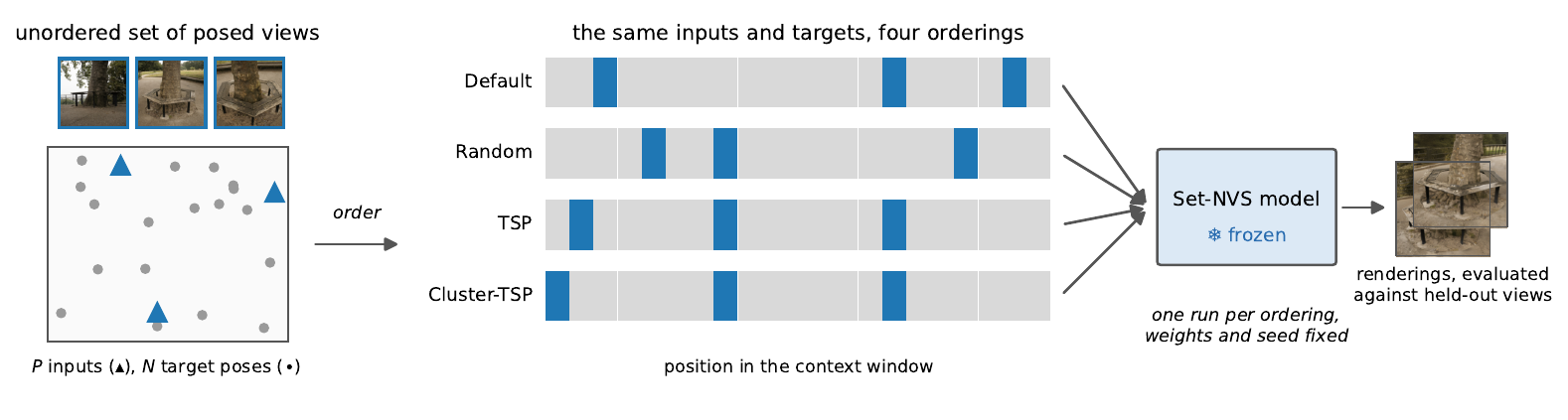}
\caption{The experimental design. A Set-NVS model receives an unordered set of $P$ input views and $N$ target poses (left). The same views are arranged in the context window under four orderings (center), and the same frozen model runs on each, evaluated against held-out ground truth (right).}
\label{fig:teaser}
\end{figure*}

From a few photographs of a scene, generative models can now render photorealistic images of that scene from new viewpoints. Sparse captures of this kind are common in applications such as virtual tours and robotics, but they provide too few views for classical multi-view reconstruction~\cite{mildenhall2020nerf, kerbl20233d} to recover the scene geometry. In its general form the task is called set novel-view synthesis (Set-NVS), where a model is given an unordered set of input views with known cameras and renders the scene at the target cameras. Because the input views form a set, their order carries no information about the scene, and the output should not, in principle, depend on that order. In practice, however, the models most widely used for the task, such as Stable Virtual Camera (SEVA)~\cite{zhou2025seva}, process the input views as a sequence and express every camera pose relative to a designated reference view. Some order must therefore be chosen, and evaluations on standard benchmarks~\cite{gao2024cat3d, kong2024eschernet, zhou2025seva} typically present the views in the order the dataset provides. That ordering is not usually reported alongside the fidelity results, and if it affects visual fidelity non-trivially, we should study it systematically.

To make this precise, we adopt the definition that a Set-NVS method is invariant to the order of its input views and equivariant to the order of its target cameras. Any model that accepts several input views and renders several target views can be evaluated on the task, whether or not it has either property. SEVA, the most widely used open model of this kind, encodes each camera by a Pl\"{u}cker embedding, which depends on the camera's position and viewing direction in space. The embedding, however, is expressed relative to the first input camera, so reordering the same views changes the embedding of every camera in the set. Whether the rendered images change non-trivially as a result is an empirical question.

We investigate this question by presenting the same input views and target poses to SEVA under several orderings of the model's context, from the order the dataset provides to orderings we construct from the camera poses. The choice of ordering alone changes the peak signal-to-noise ratio (PSNR) of the renderings by up to 3.4 dB across practical orderings, which is comparable to the differences reported between published methods, and a random permutation widens the gap to 14.6 dB. When we extend this protocol to other architectures, we find that models that anchor their camera-pose representation to a designated reference view show the sensitivity, while for models without such an anchor the ordering has little effect.

To characterize the source of the sensitivity, we relate the fidelity of each rendered view to the camera geometry of the input set. We also examine how each ordering arranges the views in the context window. The analysis motivates a training-free reordering computed from the camera poses, which we evaluate in two settings. First, we measure the change in fidelity on the rendered views directly. Second, we distil the views into 3D Gaussian Splatting~\cite{kerbl20233d} and measure whether the improvement persists in the reconstruction. Concurrent work~\cite{wu2026framecrafter, wang2025pi3} avoids the sensitivity by retraining permutation-equivariant architectures. Equivariance, however, does not guarantee fidelity, and the two properties appear largely independent. SEVA is a strong open scene-level model, and there is practical value in making the most of an order-sensitive model. We ask what a trained model can achieve at inference time, and which details of an evaluation should be reported for fidelity results to be comparable across papers.

In summary, we make three contributions. 1) We present a systematic analysis of ordering effects in generative Set-NVS, across five architectures under one protocol, and show that the sensitivity depends on how each model represents its camera poses. 2) We characterize the source of the sensitivity by relating the fidelity of each rendered view to the camera geometry of the input set and to its placement in the context window. 3) We introduce Cluster-TSP, a training-free reordering computed from the camera poses, which improves fidelity without additional model evaluations, both on the rendered views and after 3D Gaussian Splatting distillation. Our results indicate that the context ordering is part of the evaluation setup and should be reported alongside the model and the dataset.

The remainder of the paper is organized as follows. In Section~\ref{sec:related}, we review related work on order sensitivity in sequence models and on generative view synthesis. In Section~\ref{sec:problem}, we formalize the task and the orderings we study. In Section~\ref{sec:experiments}, we describe the experiments, and in Section~\ref{sec:results} we present the results. In Section~\ref{sec:discussion}, we discuss the implications, and in Section~\ref{sec:conclusion} we conclude with a summary of our findings and their limitations.

%% file: sec/2_related.tex
\section{Related work}
\label{sec:related}

Sequence models can depend on the order of inputs that have no natural order. In language models, the same few-shot examples can yield accuracy anywhere from strong to chance level depending on their order, and a training-free reordering of the examples closes much of this gap~\cite{lu2022fantastically}. The order of premises likewise changes reasoning accuracy by more than 30\%~\cite{chen2024premise}, and the effect persists in current instruction-tuned models~\cite{arxiv250204134}. Such biases arise in the architecture itself, where causal masking and depth push attention toward early tokens~\cite{wu2025emergence} even in transformers that are otherwise permutation-equivariant~\cite{xu2024permutation}. Video diffusion transformers concentrate attention in the first latent frame~\cite{wen2025attention}, vision transformers repurpose low-information tokens as global registers~\cite{darcet2024registers}, and multi-image vision-language models change their answers when the images are swapped~\cite{tian2025position}. In 3D vision, the same bias takes the form of a dependence on the reference frame. Feed-forward geometry models anchor their world frame to the first image~\cite{wang2025vggt, yang2025fast3r}, their accuracy varies with the choice of that reference view~\cite{tang2024mvdust3r}, and recent architectures remove the anchor altogether~\cite{wang2025pi3, rayrope2026}. The work closest to ours, FrameCrafter~\cite{wu2026framecrafter}, recasts sparse novel-view synthesis as video completion and retrains its architecture to be permutation-invariant. Its ablations ask whether a good input ordering would have sufficed, and even its retrained variant that keeps the first view as the coordinate frame varies by less than half a decibel across permutations. We ask the complementary question, for models that are already trained, of how large the effect is and which property of an architecture predicts it.

The candidate architectures differ mainly in how the camera pose enters the network. Diffusion-based view synthesis began with single-image conditioning~\cite{watson2023novel, liu2023zero1to3, voleti2024sv3d} and moved to multi-view methods with explicit consistency mechanisms~\cite{liu2024syncdreamer, shi2024mvdream}. Among models that accept several input views and render several target views, SEVA~\cite{zhou2025seva} and CAT3D~\cite{gao2024cat3d} inflate image diffusion backbones with attention across the views, and both express their camera embeddings relative to a reference camera, as Pl\"{u}cker coordinates~\cite{zhang2024raydiffusion} in SEVA and as ray maps in CAT3D. The Diffusion Forcing Transformer (DFoT)~\cite{song2025dfot} conditions a video transformer on a variable-length history whose poses are normalized by the first frame. EscherNet~\cite{kong2024eschernet} instead rotates attention queries and keys by each view's own camera pose, a scheme it calls camera positional encoding (CaPE), and uses no positional encoding along the frame axis. MVGenMaster~\cite{cao2025mvgenmaster} conditions on metric 3D priors and randomizes the frame order for half of its training sequences, and the Large View Synthesis Model (LVSM)~\cite{jin2025lvsm} feeds Pl\"{u}cker-ray tokens to a plain transformer with no positional channel. VaLID~\cite{li2025valid} fuses a variable number of posed views into a fixed-size conditioning token, while CausNVS~\cite{causnvs2025} adopts an autoregressive design that is ordered by construction. Set-input architectures~\cite{zaheer2017deep, qi2017pointnet, lee2019set} mark the far end of this range, with permutation invariance guaranteed by design. The five architectures we evaluate cover this spectrum, from a designated reference view to no positional channel at all.

The choice of views to condition on has received more attention than the order of presenting them. CAT3D groups target views by camera proximity and conditions each group on its nearest inputs~\cite{gao2024cat3d}. ReconFusion conditions on the three nearest observed cameras~\cite{wu2024reconfusion}, ZeroNVS anchors its score distillation on pre-sampled novel views~\cite{sargent2024zeronvs}, and active view selection chooses which cameras to capture next~\cite{jiang2024fisherrf}. AR-1-to-3~\cite{zhang2025ar1to3} observes that targets closer to an input view are generated with higher fidelity, and generates near-to-far on that basis. We quantify that observation on scene-level data and, unlike these works, treat the ordering of a fixed set of inputs and target poses as the variable under study.

Studying that variable fairly depends on the metrics. Fidelity against a held-out view, measured by PSNR, is the standard in Set-NVS evaluation~\cite{gao2024cat3d, zhou2025seva}, and its limits for generative outputs are known. MEt3R~\cite{asim2025met3r} measures multi-view consistency without ground truth, and task-aware studies show that pixel metrics can misrank generative models~\cite{stern2026appreciate}. We therefore report pixel-level fidelity together with perceptual and distributional metrics, both before and after 3D reconstruction, so that no claim rests on a single metric.

%% file: sec/3_problem.tex
\section{Problem formulation}
\label{sec:problem}

In this section, we define the Set-NVS task, introduce the two quantities by which we describe an ordering, and construct the four ordering strategies that the experiments compare.

\subsection{Set novel-view synthesis}
\label{sec:task}
Set novel-view synthesis takes an unordered set of $P$ input images $\{I_i\}_{i=1}^P$ with calibrated cameras $\{c_i\}_{i=1}^P$ and $N$ target camera poses $\{c_t^{\star}\}_{t=1}^N$, and returns $N$ rendered views at the target poses,
\begin{equation}
\label{eq:setnvs}
\{\hat{I}_t^{\star}\}_{t=1}^N
   = f\bigl(\{(I_i, c_i)\}_{i=1}^P,\; \{c_t^{\star}\}_{t=1}^N \bigr).
\end{equation}
A Set-NVS method is invariant to the order of its input views and equivariant to the order of its target poses, and it receives no information about the scene beyond the views and the cameras themselves. Any model with this input-output form can be evaluated on the task. We call this setting \emph{single-pass}, and we reserve the term Set-NVS method for models that also have the invariance. SEVA exposes the form but not the invariance. Its published recipe also offers a two-pass alternative, the anchor-frame protocol, which selects a trajectory family for each scene, derives anchor cameras from the scene bounds, synthesizes the anchors first, and conditions the second pass on inputs and anchors together. Because this protocol consumes scene information that the task definition does not provide, we report it only as a reference upper bound in the supplementary material, where we also show that it removes the ordering sensitivity.

\subsection{Smoothness and coverage}
\label{sec:quantities}
Throughout the paper, an evaluation instance consists of $P$ input views with known cameras and $N$ target poses, and the only quantity varied between runs on the same instance is the ordering of these $P+N$ views in the context window. A model that processes the views as a sequence arranges them in an ordering $\pi$. The task itself is indifferent to $\pi$, but the network need not be, and $\pi$ is therefore an implicit variable of every Set-NVS evaluation, usually left as the order in which the dataset stores the views. We describe an ordering by two quantities. Smoothness,
\begin{equation}
\label{eq:smoothness}
S(\pi) = \sum_{k=0}^{P+N-2} d\!\bigl(\pi_k, \pi_{k+1}\bigr),
\end{equation}
is the total distance in pose space between consecutive views in the sequence; an ordering with small $S$ makes short jumps from each view to the next. Coverage,
\begin{equation}
\label{eq:coverage}
K(\pi) = \tfrac{1}{N} \sum_{t \in \mathcal{T}}
            \min_{i \in \mathcal{I}}
            \bigl|\, \pi^{-1}(t) - \pi^{-1}(i)\, \bigr|,
\end{equation}
with $\mathcal{T}$ and $\mathcal{I}$ the target and input index sets and $\pi^{-1}(\cdot)$ the position in $\pi$, is the mean distance in the sequence from each target to its nearest input view; an ordering with small $K$ places every target beside an input. Both quantities rest on a distance $d$ between cameras, for which we use the $L_2$ distance between Pl\"{u}cker ray bundles~\cite{hartley2003multiple, zhang2024raydiffusion}, the same representation SEVA uses to encode its cameras. Two cameras are close under this distance when they view the same part of the scene from similar directions, which makes $d$ a working proxy for the overlap between an input and a target.

\subsection{Ordering strategies}
\label{sec:orderings}
We compare four orderings of the same inputs and target poses. Default keeps the order in which the dataset stores them. Random draws a uniform permutation. TSP arranges all $P+N$ cameras along a shortest path, computed as a traveling salesman problem (TSP) over $d$, and so minimizes smoothness. Cluster-TSP (Algorithm~\ref{alg:ctsp}) instead prioritizes coverage. It assigns each target to its nearest input view, orders the inputs by a TSP over the input cameras alone, and emits each input followed by its targets along a greedy path that exits toward the next input. Which orderings differ in practice depends on the capture. On orbits and smooth pans, Default already makes short jumps and keeps targets near inputs, while on scattered captures the selected input views are separated by long stretches of the sequence, and the constructed orderings change the ordering most. We report smoothness and coverage for every ordering and dataset in the supplementary material.

\begin{algorithm}[!ht]
\caption{Cluster-TSP ordering}
\label{alg:ctsp}
\begin{algorithmic}[1]
\REQUIRE Pl\"{u}cker distance matrix $D \in \mathbb{R}^{(P+N)\times(P+N)}$, input indices $\mathcal{I}$, target indices $\mathcal{T}$
\ENSURE ordering $\pi$ over all $P+N$ views
\STATE $\mathcal{K}_c \leftarrow \emptyset$ for each $c \in \mathcal{I}$
\FOR{$t \in \mathcal{T}$}
    \STATE $c^{*} \leftarrow \arg\min_{c \in \mathcal{I}} D[t,c]$ \hfill \{nearest input\}
    \STATE $\mathcal{K}_{c^{*}} \leftarrow \mathcal{K}_{c^{*}} \cup \{t\}$
\ENDFOR
\STATE $\pi_{\mathcal{I}} \leftarrow \textsc{SolveTSP}(D[\mathcal{I},\mathcal{I}])$ \hfill \{inter-input order\}
\STATE $\pi \leftarrow [\,]$
\FOR{$j = 0$ \TO $|\mathcal{I}|-1$}
    \STATE $c \leftarrow \pi_{\mathcal{I}}[j]$;\; $c' \leftarrow \pi_{\mathcal{I}}[j+1]$ if defined else \textsc{None}
    \STATE $\pi_{\mathrm{loc}} \leftarrow \textsc{GreedyPath}(D,\ \{c\} \cup \mathcal{K}_c,\ \mathrm{start}=c,\ \mathrm{exit}=c')$
    \STATE $\pi \leftarrow \pi \,\Vert\, \pi_{\mathrm{loc}}$
\ENDFOR
\RETURN $\pi$
\end{algorithmic}
\end{algorithm}

%% file: sec/4_protocol.tex
\section{Experiments}
\label{sec:experiments}

We evaluate five models that differ in how the camera pose enters the network, on datasets where the same instances can be evaluated under every ordering, and with metrics that go beyond pixel fidelity.

The five models differ in whether their camera-pose representation is anchored to a designated reference view. SEVA~\cite{zhou2025seva}, the primary model, inflates the Stable Diffusion 2.1 image backbone into a multi-view model in the style of CAT3D. Its per-view Pl\"{u}cker embeddings are expressed in the frame of its first input camera. DFoT~\cite{song2025dfot} is a video transformer that likewise normalizes camera poses by its first context frame. EscherNet~\cite{kong2024eschernet}, by contrast, rotates attention queries and keys by each view's own camera pose through CaPE. It carries no positional encoding along the frame axis. MVGenMaster~\cite{cao2025mvgenmaster} conditions a CAT3D-style latent diffusion model on metric 3D priors. Per its released training configuration, it also randomizes the frame order for half of its training sequences. LVSM~\cite{jin2025lvsm} feeds per-view Pl\"{u}cker-ray tokens to a plain transformer with no positional channel. All models run from their released checkpoints with no fine-tuning or weight change.

The models are evaluated on three scene-level datasets, Mip-NeRF 360~\cite{barron2022mipnerf360} (9 scenes with 360-degree captures), CO3D~\cite{reizenstein2021common} (10 object-centric orbits), and RealEstate10K~\cite{zhou2018stereo} (5 forward-facing pans). Instances follow the sparse-view split of ReconFusion~\cite{wu2024reconfusion} at $P \in \{3, 6, 9\}$, where input views are chosen by K-means over the camera centers and the remaining frames serve as targets. SEVA, MVGenMaster, and LVSM run on the same 24 scenes, the same splits, and the same stored permutations, so the comparison across these three architectures changes nothing but the model. DFoT runs on the five RealEstate10K scenes at $P \in \{3, 6\}$. Its scattered sparse-view inputs lie outside the smooth trajectories it was trained on, and its absolute PSNR is correspondingly low. EscherNet runs on 30 Google Scanned Objects~\cite{downs2022google} at its published $P \in \{3, 5, 10\}$. Each combination of scene, view count, and ordering is one run; the per-model run counts are given in the supplementary material.

We judge the outputs of each run by two notions of fidelity, conditional and distributional, together with a separate measure of cross-view consistency. Conditional fidelity asks how closely each rendered view matches the ground-truth image at its target camera, and is measured per image by PSNR, by structural similarity (SSIM), which compares images by their local structure, and by learned perceptual image patch similarity (LPIPS), which compares deep features and tracks human judgements of similarity. PSNR, SSIM, and LPIPS are often regarded as reconstruction metrics and considered weak for generative tasks. In Set-NVS they are well suited, because whether a generated view agrees with the scene that the input views define can only be measured against the held-out image at that camera, while FID and KID judge realism over a collection of images and do not measure this agreement. Distributional fidelity asks instead whether the rendered views resemble real images as a collection, without reference to any particular ground truth, and is measured by the Fr\'{e}chet inception distance (FID) and its small-sample counterpart, the kernel inception distance (KID), over the pooled outputs of a run. The two can disagree, because a rendered view can be plausible while depicting the wrong content for its camera, which conditional metrics penalize and distributional metrics do not. Views that are each plausible can also disagree with one another about the scene, and a reconstruction inherits that disagreement, so cross-view consistency is measured separately by MEt3R~\cite{asim2025met3r} on views rendered after distillation into 3D Gaussian Splatting (3DGS). We also measure pose drift. A generated frame drifts when it matches the ground-truth image of a different camera in its scene better than the ground truth of the camera it was asked to render, by more than 0.5 dB in PSNR. For each ordering, we report the fraction of its generated frames that drift. Absolute PSNR at $P = 3$ on unbounded scenes is modest (11 to 25 dB), because a few input views constrain such scenes only weakly. The claims therefore rest on paired differences between orderings of the same inputs and target poses, and these differences lie an order of magnitude above the measurement noise. Sampling settings, seeds, the effect of noise realizations under reordering, evaluation resolution, distillation hyperparameters, the pose-drift computation, and the reproduction of each model's published numbers are given in the supplementary material.

%% file: sec/5_results.tex
\section{Results}
\label{sec:results}

We first measure the sensitivity across the five architectures, then analyze it on SEVA, follow it into 3D reconstruction, and show what it looks like.

\subsection{Ordering sensitivity across architectures}
\label{sec:crossarch}

\begin{figure}[!ht]
\centering
\includegraphics[width=\linewidth]{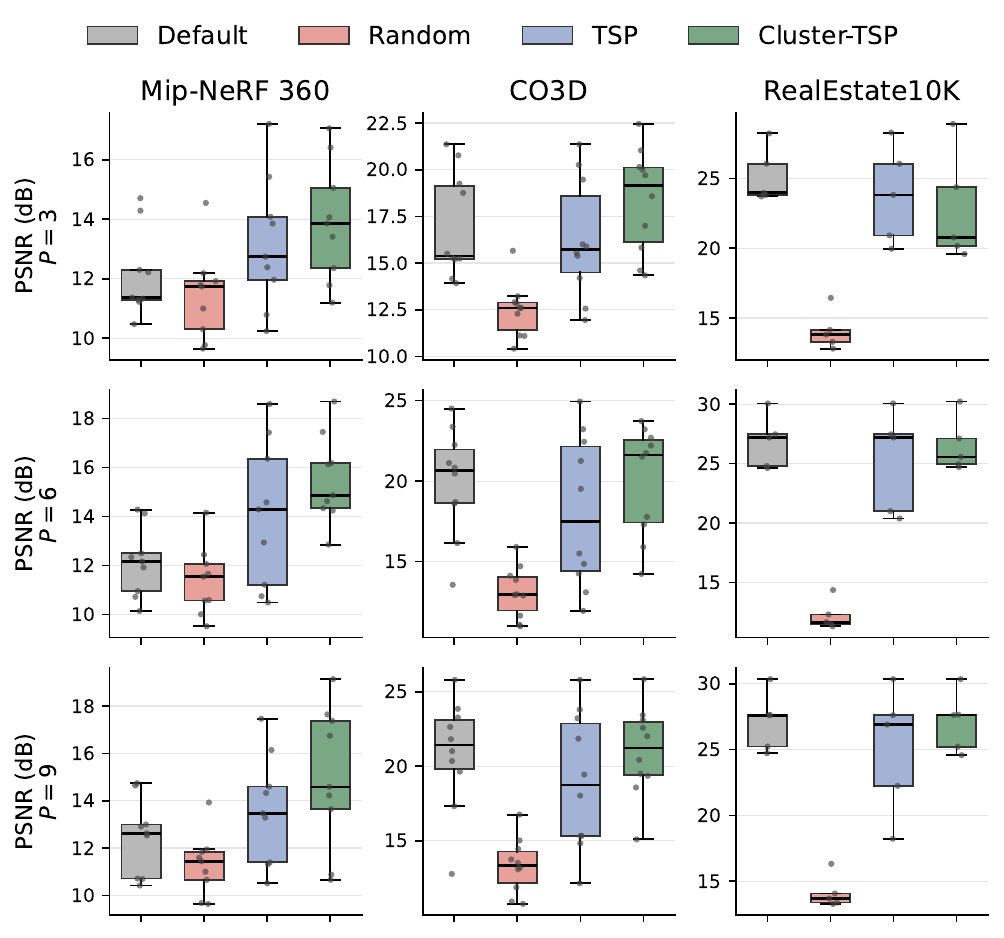}
\caption{Per-scene mean PSNR for SEVA under the four orderings, per dataset and view count.}
\label{fig:boxplots}
\end{figure}

Across the five models, the size of the ordering effect divides along the anchor property, from several decibels on the two anchored models down to hundredths of a decibel on the three without an anchor (Table~\ref{tab:ladder}). On SEVA, the three practical orderings, Default, TSP, and Cluster-TSP, differ by up to 3.4 dB in mean PSNR within a dataset and view count (Table~\ref{tab:seva}), and a random permutation widens the spread to 14.6 dB. The comparison is sharpest within a single scene, where the same views and the same targets are generated and only the ordering changes. There, the ordering alone moves PSNR by 6.9 dB at the median. Figure~\ref{fig:boxplots} shows the distributions. Cluster-TSP leads on Mip-NeRF 360 at every view count and on CO3D at three views, with the orderings within a tenth of a decibel on the orbits beyond. The smooth Default pan is already the best ordering on RealEstate10K, and Random is worst in nearly every case. DFoT reproduces the effect on an independent architecture, with a median within-scene spread of 4.5 dB, although it runs outside its training distribution and does not rank the orderings the way SEVA does. The three models without an anchor lie at 0.4 dB or below by the same measure, and LVSM returns byte-identical images under repeated permutations. In these experiments, ordering sensitivity is therefore not a property of generative view synthesis as such. It appears where the pose representation is anchored to a reference view, and it is largely absent where every view carries its own pose.

\input{tables/tab_seva_metrics}

\subsection{Analysis}
\label{sec:structure}

In every model we test, the fidelity of a rendered view falls as its camera moves away from the nearest input view. Pooled over all SEVA runs, the correlation between this distance and per-frame PSNR is $-0.50$, and the relationship also holds on the order-robust models and on a single-image baseline, so it is a property of the task, shared by every architecture we test. On SEVA, however, the same views at the same distances still change by several decibels when only their ordering changes. Distance alone therefore cannot account for the full spread.

What the ordering changes is described by smoothness and coverage. Orderings that place each target beside an input view in the context window, and that avoid large jumps in pose between consecutive views, score higher on SEVA. The reading is simple. Sequence-conditioned generation struggles on targets that lie far in pose from every input. Orderings that keep each target beside an input mitigate this. This pattern suggests that the model uses proximity in the context window as a proxy for proximity in space. Table~\ref{tab:coupling} states this quantitatively. Across the four orderings, mean fidelity rises monotonically with the strength of the distance-fidelity relationship that the ordering preserves.

\input{tables/tab_coupling}

The same two quantities predict where Cluster-TSP helps. On the Mip-NeRF 360 spirals, Default is neither smooth nor covering. Cluster-TSP shortens the pose path by a third, places every target next to an input, and gains up to 3.4 dB. On the CO3D orbits, Default already places an input near every target, and the gain shrinks to 1.4 dB at three views and disappears beyond. On the RealEstate10K pans, Default is already the best available ordering, and Cluster-TSP loses 2.4 dB. Averaged over all SEVA runs, Cluster-TSP gains 1.0 dB over Default and Random loses 5.6 dB, while TSP shows that smoothness without coverage is not enough. The effect also survives where pixel metrics are most reliable, since on the targets closest to the inputs the spread remains 2.5 to 3.5 dB. The smoothness and coverage values for every ordering, the regression analysis behind these statements, and the comparison of candidate pose distances are in the supplementary material.

\subsection{Distillation into 3D Gaussian Splatting}
\label{sec:downstream}

The upstream gain persists after reconstruction. Distilling SEVA's outputs into 3DGS with uniform per-view weighting, Cluster-TSP improves over Default on all eight Mip-NeRF 360 scenes at three input views, by 1.3 dB on average, and the gain holds at six views and remains positive at nine (Table~\ref{tab:downstream}). SSIM and LPIPS move with it, and so do the metrics PSNR does not see, with FID dropping by 22 points and MEt3R, the reference-free consistency measure, improving as well. On CO3D the downstream gain is smaller and not consistent across view counts, matching the upstream saturation on orbits. Two facts locate the gain. Upstream, FID is nearly flat across orderings, because individually the generated frames look equally plausible whichever ordering produced them. Only after the frames are aggregated does the gap open, since a splatting trainer needs its views to agree on where the geometry is, and views generated under a poor ordering, drifted or hallucinated, do not. The improvement is made at inference time, by the ordering, before any reconstruction begins.

\input{tables/tab_downstream}

\subsection{Qualitative results}
\label{sec:qualitative}

\begin{figure*}[t!]
\centering
\includegraphics[width=\textwidth]{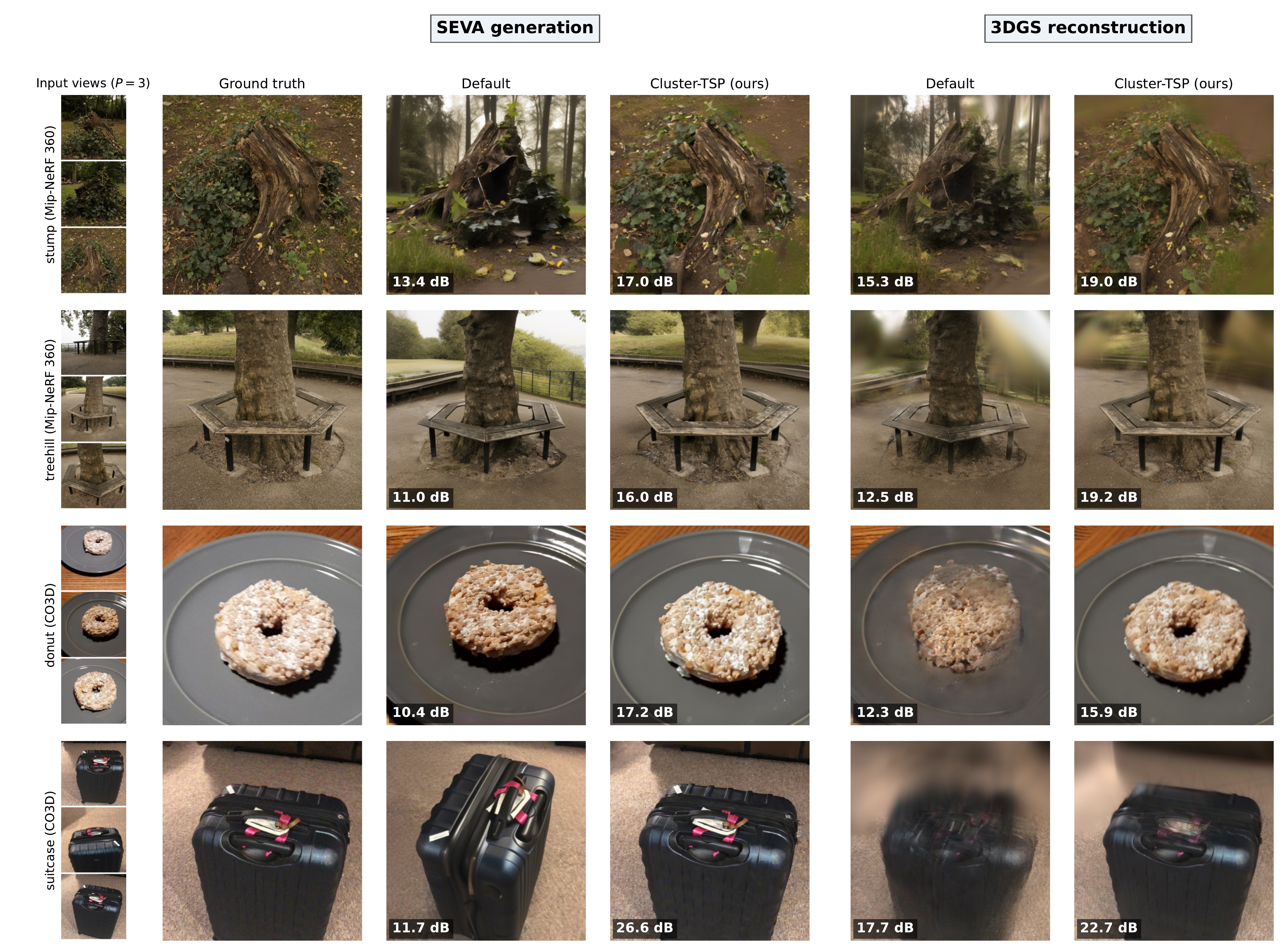}
\caption{SEVA generations and the 3DGS reconstructions distilled from them, under Default and Cluster-TSP at $P=3$. Each row shows one scene's input views, the ground truth at one target camera, the generations, and the reconstructions rendered at the same camera, with per-view PSNR labels. Rows show the frames with the largest Cluster-TSP-minus-Default gap per scene, and scene-level averages are in Table~\ref{tab:downstream}.}
\label{fig:qualitative}
\end{figure*}

Figure~\ref{fig:qualitative} shows what the numbers look like, for two Mip-NeRF 360 scenes and two CO3D objects at three input views. Under the Default ordering, SEVA hallucinates content that the inputs do not support, such as the forest behind the stump, and its errors go beyond blur. On the treehill target, the generated view matches a camera five test frames away better than the camera that was requested, while under Cluster-TSP the same target matches its own camera. We call this failure pose drift. Under a poor ordering, the model renders a plausible image of the wrong viewpoint. Table~\ref{tab:drift} quantifies the failure over every run. Under Default, half of the generated frames depict a different camera better than the one requested, under Cluster-TSP about a fifth do, and under a random permutation nearly all do. On the RealEstate10K pans no Default frame drifts, so drift appears where the ordering contradicts the capture geometry.
\input{tables/tab_drift} Distributional metrics do not detect pose drift, which is the disagreement between the two notions of fidelity that Section~\ref{sec:experiments} anticipated. The right half of the figure shows the consequence for reconstruction. Distilled into 3DGS, the drifted and hallucinated views disagree about where the geometry is, and the trainer covers the disagreement with fog and broken structures, while the Cluster-TSP reconstructions of the same scenes stay clean.

%% file: tables/tab_seva_metrics.tex
\begin{table*}[t!]
\centering
\small
\setlength{\tabcolsep}{8pt}
\begin{tabular}{@{}lccccccccc@{}}
\toprule
 & \multicolumn{3}{c}{Mip-NeRF 360} & \multicolumn{3}{c}{CO3D} & \multicolumn{3}{c}{RealEstate10K} \\
\cmidrule(lr){2-4}\cmidrule(lr){5-7}\cmidrule(lr){8-10}
Ordering & PSNR$\uparrow$ & SSIM$\uparrow$ & LPIPS$\downarrow$ & PSNR$\uparrow$ & SSIM$\uparrow$ & LPIPS$\downarrow$ & PSNR$\uparrow$ & SSIM$\uparrow$ & LPIPS$\downarrow$ \\
\midrule
Default & 12.2 & 0.224 & 0.576 & 19.2 & 0.541 & 0.373 & \textbf{26.4} & \textbf{0.863} & \textbf{0.109} \\
Random & 11.4 & 0.190 & 0.630 & 13.0 & 0.377 & 0.597 & 13.5 & 0.553 & 0.512 \\
TSP & 13.6 & 0.262 & 0.496 & 17.8 & 0.493 & 0.430 & 24.7 & 0.813 & 0.146 \\
Cluster-TSP & \textbf{14.8} & \textbf{0.304} & \textbf{0.429} & \textbf{19.8} & \textbf{0.557} & \textbf{0.340} & 25.5 & 0.843 & 0.138 \\
\bottomrule
\end{tabular}
\caption{SEVA under the four orderings: mean PSNR, SSIM, and LPIPS per dataset, averaged over scenes and view counts. Bold marks the best ordering per column. Per-view-count breakdowns are in Figure~\ref{fig:boxplots} and the supplementary material.}
\label{tab:seva}
\end{table*}

%% file: tables/tab_coupling.tex
\begin{table}[!ht]
\centering
\small
\setlength{\tabcolsep}{8pt}
\begin{tabular}{@{}lcc@{}}
\toprule
Ordering & Distance-fidelity $\overline{|\rho|}$ & Mean PSNR$\uparrow$ (dB) \\
\midrule
Random & 0.172 & 12.5 \\
TSP & 0.288 & 17.7 \\
Default & 0.365 & 18.1 \\
Cluster-TSP & \textbf{0.372} & \textbf{19.1} \\
\bottomrule
\end{tabular}
\caption{Mean within-run correlation between each target's distance to its nearest input view and its PSNR, and mean PSNR, per ordering, averaged over the 72 SEVA runs of each ordering. Fidelity rises with the strength of the distance-fidelity relationship that the arrangement preserves.}
\label{tab:coupling}
\end{table}

%% file: tables/tab_downstream.tex
\begin{table}[!ht]
\centering
\small
\setlength{\tabcolsep}{5pt}
\begin{tabular}{@{}llrrrr@{}}
\toprule
Dataset & $P$ & $n$ & $\Delta$PSNR (dB) & $\Delta$SSIM & $\Delta$LPIPS \\
\midrule
Mip-NeRF 360 & 3 & 8 & $+$1.28$^{*}$ & $+$0.031 & $-$0.063 \\
Mip-NeRF 360 & 6 & 8 & $+$2.14$^{*}$ & $+$0.055$^{*}$ & $-$0.105$^{*}$ \\
Mip-NeRF 360 & 9 & 8 & $+$1.14 & $+$0.015 & $-$0.052 \\
CO3D & 3 & 8 & $+$1.15 & $+$0.020 & $-$0.031 \\
CO3D & 6 & 5 & $-$0.78 & $-$0.012 & $+$0.017 \\
CO3D & 9 & 5 & $-$0.45 & $+$0.001 & $-$0.004 \\
\bottomrule
\end{tabular}
\vspace{4pt}

\setlength{\tabcolsep}{4pt}
\resizebox{\linewidth}{!}{%
\begin{tabular}{@{}lcccccc@{}}
\toprule
$P{=}$3, Mip-NeRF 360 & PSNR$\uparrow$ & SSIM$\uparrow$ & LPIPS$\downarrow$ & FID$\downarrow$ & KID$\downarrow$ & MEt3R$\downarrow$ \\
\midrule
Default & 13.38 & 0.299 & 0.648 & 198.1 & 0.089 & 0.549 \\
Cluster-TSP & \textbf{14.66} & \textbf{0.330} & \textbf{0.561} & \textbf{176.0} & \textbf{0.070} & \textbf{0.410} \\
\bottomrule
\end{tabular}}
\caption{3DGS reconstructions of SEVA outputs, Cluster-TSP against Default with uniform per-view weighting. Top: paired differences (Cluster-TSP minus Default) per dataset and view count over $n$ scenes; $^{*}$ marks $p < 0.01$ (paired $t$-tests, details in the supplementary material). Bottom: all metric families on Mip-NeRF 360 at $P=3$, averaged over scenes.}
\label{tab:downstream}
\end{table}

%% file: tables/tab_drift.tex
\begin{table}[!ht]
\centering
\small
\setlength{\tabcolsep}{4.5pt}
\begin{tabular}{@{}lcccc@{}}
\toprule
Ordering & Mip-NeRF 360 & CO3D & RealEstate10K & All \\
\midrule
Default & 81\% & 29\% & 0\% & 49\% \\
Random & 96\% & 93\% & 94\% & 94\% \\
TSP & 54\% & 49\% & 16\% & 48\% \\
Cluster-TSP & \textbf{31\%} & \textbf{17\%} & 10\% & \textbf{22\%} \\
\bottomrule
\end{tabular}
\caption{Fraction of SEVA's generated frames that drift (defined in Section~\ref{sec:experiments}), per ordering, over all scenes and view counts. A stricter 1 dB margin gives nearly identical fractions (supplementary material).}
\label{tab:drift}
\end{table}

%% file: sec/6_discussion.tex
\section{Discussion}
\label{sec:discussion}

\input{tables/tab_ladder}

The main observation of this paper is that ordering sensitivity exists at all in a set-valued task. Overlap between inputs and targets does help, since fidelity falls with the distance from a target to its nearest input view in every model we test, but it is only part of the picture. With the views and the targets fixed, the overlap is fixed too. Different context orderings of the same inputs and target poses still change the fidelity by 6.9 dB at the median. They also change the strength of the distance-fidelity correlation itself. Overlap therefore explains part of the task's difficulty, and the ordering effect exists on top of it.

The source of the sensitivity involves both the architecture and the training. SEVA's architecture treats the views almost symmetrically, with no positional encoding across them. Its one asymmetry is that every camera is expressed relative to the first input view. Even so, SEVA is strongly order-sensitive, and this does not follow from the architecture alone. The likely source is its training on ordered video sequences. MVGenMaster, in contrast, converts its reference views into a 3D point cloud through metric depth. The generation is conditioned on this point cloud, which carries no frame order, so order robustness is expected. DFoT's different ordering preferences fit the same account, because models trained in different ways have no reason to prefer the same orderings, yet both anchored models show the sensitivity. Predicting whether a model will be order-sensitive therefore requires knowing what the architecture does with the sequence and how the model was trained.

Cluster-TSP addresses smoothness and coverage at the same time. Its clusters place each target next to an input view in the sequence, which gives coverage. Its paths within and between the clusters keep consecutive views close in pose, which gives smoothness. The gain is not a pixel-level artifact, since the ordering changes SSIM and LPIPS along with PSNR. Because LPIPS is a perceptual metric, the change is perceptual as well as pixel-level. The wrong-camera renderings in Figure~\ref{fig:qualitative} are the typical case under Default, since half of all generated frames match a different camera better than the requested one, while under Cluster-TSP about a fifth do. A drifted frame is still a plausible image, which is why the conditional metrics detect the failure and the distributional metrics do not. After distillation, FID and MEt3R become the relevant measures, because they compare and combine views, and Section~\ref{sec:downstream} reports the gain in both.

%% file: tables/tab_ladder.tex
\begin{table}[!ht]
\centering
\small
\setlength{\tabcolsep}{3.5pt}
\resizebox{\linewidth}{!}{%
\begin{tabular}{@{}lllcc@{}}
\toprule
Model & Backbone & Pose conditioning & Anchor & Sensitivity \\
\midrule
SEVA & image diffusion & Pl\"{u}cker, first-camera frame & yes & 6.9 dB \\
DFoT & video transformer & first-frame normalization & yes & 4.5 dB \\
MVGenMaster & latent diffusion & metric 3D priors & no & 0.4 dB \\
EscherNet & multi-view diffusion & relative poses (CaPE) & no & 0.2 dB \\
LVSM & plain transformer & Pl\"{u}cker rays per view & no & $<$0.01 dB \\
\bottomrule
\end{tabular}}
\caption{The five architectures, their pose representation, and the measured ordering sensitivity, given as the median over scenes and view counts of the PSNR spread across the four orderings. Datasets and view counts per model are given in Section~\ref{sec:experiments}.}
\label{tab:ladder}
\end{table}

%% file: sec/7_limitations_conclusion.tex
\section{Conclusion}
\label{sec:conclusion}

In this paper, we investigated how the ordering of fixed input views and target poses within the model context changes what a generative view-synthesis model renders. We measured the effect across five architectures, characterized its origin, and showed how to exploit it without training.

The first of three findings is that even for a set-valued task, strong current models with reference-anchored pose representations are sensitive to the ordering of their context, and that choosing the ordering well improves fidelity without additional model evaluations. The second finding is that the choice of ordering is not arbitrary. Orderings that preserve a stronger correlation between each target's distance to its nearest input view and its fidelity also render better views overall, and Cluster-TSP is designed to exploit this regularity. The third finding is that the gain transfers to reconstruction, where it appears in conditional fidelity, in distributional fidelity, and in cross-view consistency alike.

The remaining gap is mechanistic, because our taxonomy and coupling results identify which models show the sensitivity and which orderings reduce it, and the computation that produces it remains open. In future work, we plan to probe the architectures directly, through their attention maps and the way pose information propagates across views, to explain the sensitivity mechanistically and to predict which future architectures will show it. Until then, ordering is a controllable variable of sequence-based view synthesis, and reporting it costs nothing.

%% file: sec/8_supplementary.tex
This document provides the material that the main paper defers: experimental details, extended ordering analyses, full per-view-count results, the analysis apparatus, the pose-drift computation, the reference-view interventions, downstream details, the anchor-frame protocol, additional qualitative results, and the reproducibility checklist. Section letters below are referenced from the main paper as ``the supplementary material''. Throughout, a \emph{run} is one combination of scene, view count $P$, and ordering, matching the main paper's usage. Unless noted otherwise, statistics over the four orderings are computed from the same per-frame records as the main paper's tables, and the control experiments are identified where they appear.

\section{Experimental details}\label{supp:details}

\paragraph{Models and checkpoints.}
All five models run from their publicly released checkpoints with no fine-tuning or weight change. Stable Virtual Camera (SEVA)~\cite{zhou2025seva} is the released 1.3B-parameter model. The Diffusion Forcing Transformer (DFoT)~\cite{song2025dfot}, EscherNet~\cite{kong2024eschernet}, MVGenMaster~\cite{cao2025mvgenmaster}, and the Large View Synthesis Model (LVSM)~\cite{jin2025lvsm} likewise use their published checkpoints. The single-image baseline for the distance-fidelity check is Zero-1-to-3-XL~\cite{liu2023zero1to3}.

\paragraph{Run counts.}
Across the four orderings, the study contains 1,264 runs: SEVA 288, MVGenMaster 288, LVSM 288, EscherNet 360, and DFoT 40. In addition, DFoT and LVSM were run on the complete set of six input permutations at $P = 3$, adding 30 and 144 runs respectively, and the TSP-variant ablation of Section~\ref{supp:orderings} contributes its own runs.

\paragraph{Sampling settings.}
SEVA inference uses $576 \times 576$ resolution, 30 denoising steps, a classifier-free guidance (CFG) scale of 4.0, and seed 23, with \texttt{chunk\_strategy} $=$ \texttt{nearest-gt} for the single-pass setting, matching SEVA's published demo. The anchor-frame two-pass settings are given in Section~\ref{supp:anchor}.

\paragraph{CFG calibration.}
SEVA's published default guidance scale is 2.0; this study uses 4.0 throughout for internal consistency. A calibration on six representative runs (one CO3D scene and one RealEstate10K scene at $P \in \{3, 6, 9\}$) compares Default-ordering PSNR at the two scales. The CFG-2 baseline reports higher absolute PSNR at sparse view counts, by a median of $+2.76$ dB on the CO3D scene and $+1.41$ dB on the RealEstate10K scene, a shift comparable in magnitude to the ordering spread on the same runs. Ordering effects are therefore always reported within a single guidance scale, so that ordering contrasts are not confounded by the absolute shift between scales. Table~\ref{tab:cfg-calibration} lists the per-run values.

\input{tables/supp/cfg_calibration_table}

\paragraph{Noise realizations under reordering.}
All runs on the same instance share seed 23, and the initial diffusion noise is drawn per context position from that seed. A permutation therefore changes which noise realization each target receives, in the same way that a seed change would. A three-seed study puts seed variability at $\sigma_{\text{seed}} = 0.172$ dB on SEVA (0.21 dB on DFoT), an order of magnitude below the ordering differences the paper reports, so noise reassignment is unlikely to account for the observed spreads.

\paragraph{Evaluation resolution.}
Per-image PSNR, structural similarity (SSIM), and learned perceptual image patch similarity (LPIPS, AlexNet backbone) are computed against held-out ground-truth views at $576 \times 576$, using SEVA's aspect-ratio-correcting crop of the ground truth. The Fr\'{e}chet inception distance (FID) and the kernel inception distance (KID) pool the outputs of a run against the crop-corrected ground-truth set.

\paragraph{Reproduction of published numbers.}
Each model's setup was validated before the ordering protocol was run. EscherNet's Default ordering reproduces its published 25.21 dB on Google Scanned Objects to within 0.02 dB. MVGenMaster's published benchmark numbers were reproduced within their reported range before its 288 runs. LVSM returns byte-identical images when the same permutation is repeated, which validates both its determinism and the measurement pipeline. DFoT runs outside its training distribution on the sparse-view splits, so its absolute PSNR is low, and its setup was validated on the smooth trajectories it was trained on.

\section{Ordering strategies, extended}\label{supp:orderings}

\paragraph{TSP variants.}
Two TSP variants from the view-selection literature were evaluated against unconstrained TSP on single-pass SEVA: a conditioning-first start, which forces the path to begin at an input view, and a loop-closure constraint, which preserves the TSP cycle and rotates it to start at an input. Neither improves on unconstrained TSP, and both reduce mean PSNR on every dataset (global $\Delta = -1.15$ and $-1.95$ dB, both $p < 0.001$ paired across scene and view-count groups; Table~\ref{tab:tsp-ablation}). Forcing a conditioning-first start is not the driver of ordering sensitivity, and loop-closure heuristics from classical reconstruction do not transfer to attention-based generative models. All TSP paths use the same solver.

\input{tables/supp/table_tsp_ablation}

\paragraph{Smoothness and coverage per ordering.}
Table~\ref{tab:supp-sk} reports the smoothness $S$ and coverage $K$ of the Default, TSP, and Cluster-TSP orderings, averaged over scenes and view counts; Random has no fixed values, since both quantities vary with the drawn permutation. On the Mip-NeRF 360 spirals, Cluster-TSP shortens the pose path by a third and lowers the coverage distance; on the CO3D orbits it changes little; on the RealEstate10K pans it can only lengthen the path.

\begin{table}[h]
\centering
\small
\setlength{\tabcolsep}{5pt}
\begin{tabular}{@{}llcc@{}}
\toprule
Dataset & Ordering & Coverage $K$ & Smoothness $S$ \\
\midrule
Mip-NeRF 360 & Default & 3.13 & 87.77 \\
 & TSP & 2.42 & 44.47 \\
 & Cluster-TSP & 2.52 & 59.41 \\
\addlinespace[2pt]
CO3D & Default & 2.19 & 3.88 \\
 & TSP & 2.17 & 3.76 \\
 & Cluster-TSP & 2.17 & 6.20 \\
\addlinespace[2pt]
RealEstate10K & Default & 1.33 & 1.97 \\
 & TSP & 1.35 & 2.22 \\
 & Cluster-TSP & 1.32 & 3.32 \\
\bottomrule
\end{tabular}
\caption{Coverage $K$ and smoothness $S$ per dataset and ordering, averaged over scenes and view counts; Random omitted.}
\label{tab:supp-sk}
\end{table}

\paragraph{Candidate pose distances.}
Among five candidate distances between cameras, Pl\"{u}cker $L_2$ is the strongest first-order predictor of single-pass PSNR and LPIPS, Euclidean is the strongest predictor of SSIM, and pure angular rotation is the weakest predictor throughout (Table~\ref{tab:supp-distances}). The four geometric distances excluding angular rotation cluster within $\pm 0.1$ Spearman of one another on each column, so the choice among them is not load-bearing.

\begin{table}[h]
\centering
\small
\begin{tabular}{@{}lccc@{}}
\toprule
Distance & PSNR ($\rho$) & SSIM ($\rho$) & LPIPS ($\rho$) \\
\midrule
Euclidean & $-$0.494 & \textbf{\boldmath$-$0.621} & $+$0.403 \\
Angular rotation & $-$0.365 & $-$0.396 & $+$0.365 \\
SE(3) & $-$0.482 & $-$0.593 & $+$0.410 \\
Pl\"{u}cker ($L_2$) & \textbf{\boldmath$-$0.511} & $-$0.557 & \textbf{\boldmath$+$0.468} \\
Pl\"{u}cker (angular) & $-$0.495 & $-$0.536 & $+$0.456 \\
\bottomrule
\end{tabular}
\caption{Per-frame Spearman correlations between each candidate distance to the nearest input view and the three conditional metrics, pooled over all single-pass SEVA runs. Bold marks the strongest predictor per column.}
\label{tab:supp-distances}
\end{table}

\section{Full per-view-count results}\label{supp:full}

Tables~\ref{tab:supp-perp-psnr} through~\ref{tab:supp-perp-lpips} give the per-view-count breakdowns behind the main paper's per-dataset averages, for PSNR, SSIM, and LPIPS. The three metrics rank the orderings alike in nearly every cell. Tables~\ref{tab:supp-dfot} through~\ref{tab:supp-lvsm} report the corresponding means for the other four models, in the same three metrics.

\input{tables/supp/tab_perp_psnr}
\input{tables/supp/tab_perp_ssim}
\input{tables/supp/tab_perp_lpips}

\paragraph{DFoT.}
DFoT runs on the five RealEstate10K scenes at $P \in \{3, 6\}$ (Table~\ref{tab:supp-dfot}). Across the four orderings, its per-cell spread is 2.5 to 3.6 dB, its per-scene spread reaches 7.9 dB, and its median within-scene spread is 4.5 dB. The complete permutation set at $P = 3$ spans 4.6 to 7.6 dB per scene. DFoT does not rank the orderings the way SEVA does, with Random the best ordering on average at both view counts and the winner varying by scene, so the structure analyzed in the main paper is SEVA's, while the decibel-scale sensitivity is shared.

\input{tables/supp/tab_supp_dfot}

\paragraph{EscherNet.}
On its native Google Scanned Objects benchmark at $P \in \{3, 5, 10\}$ (Table~\ref{tab:supp-eschernet}), EscherNet's per-scene spread across the four orderings has median 0.19 dB and maximum 1.07 dB over 90 scene and view-count groups.

\input{tables/supp/tab_supp_eschernet}

\paragraph{MVGenMaster and LVSM.}
On the same 24 scenes, splits, and stored permutations as SEVA (Tables~\ref{tab:supp-mvgm} and~\ref{tab:supp-lvsm}), MVGenMaster's per-cell spread across the four orderings is 0.07 to 0.42 dB, and no paired ordering contrast is distinguishable from noise. LVSM's per-cell spread is at most 0.006 dB and its per-scene spread at most 0.017 dB, so its rows in Table~\ref{tab:supp-lvsm} coincide at the displayed precision; repeated identical permutations return byte-identical images, so the residual spread is numerical noise from the attention implementation.

\input{tables/supp/tab_supp_mvgm}
\input{tables/supp/tab_supp_lvsm}

\paragraph{Interpolation and extrapolation.}
Splitting targets by whether they are bracketed by input views, every CO3D and RealEstate10K target is interpolated, and only Mip-NeRF 360 extrapolates. The ordering effect is larger on the interpolated targets. Splitting instead by distance to the nearest input, the near half of the targets, where pixel metrics are most reliable, still spans 2.5 to 3.5 dB across orderings at $P = 3$, with SSIM and LPIPS agreeing. The effect therefore does not live where PSNR is least trustworthy.

\section{Analysis apparatus}\label{supp:analysis}

This section reports the regression analysis behind the main paper's coupling table and analysis claims. For each run $c$, the within-run coupling $|\rho_c|$ is the absolute Spearman correlation between each target's Pl\"{u}cker $L_2$ distance to its nearest input view and its PSNR. The regression
\begin{equation*}
\overline{\mathrm{PSNR}}_c = \alpha + \beta\, |\rho_c| + \varepsilon_c
\end{equation*}
is fit by ordinary least squares per architecture, with 95\% confidence intervals from 2,000 percentile-bootstrap resamples at seed 23.

\begin{table}[h]
\centering\small
\setlength{\tabcolsep}{3.5pt}
\begin{tabular}{@{}lrrrrr@{}}
\toprule
Architecture & $\beta$ & 95\% CI & $R^2$ & Spearman $\rho$ & $n$ \\
\midrule
SEVA (single-pass) & 11.17 & (8.68,\,13.59) & 0.183 & 0.491 & 288 \\
EscherNet (GSO) & 1.41 & ($-$0.32,\,3.25) & 0.006 & 0.072 & 360 \\
\bottomrule
\end{tabular}
\caption{Pooled regression of per-run mean PSNR on within-run coupling. SEVA's slope is positive with a confidence interval well clear of zero; EscherNet's is indistinguishable from zero. Zero-1-to-3-XL is excluded because single-image conditioning has no ordering to vary.}
\label{tab:supp-bridge-full}
\end{table}

\paragraph{Per-dataset SEVA fits.}
Split by dataset, the SEVA slopes are all positive with confidence intervals excluding zero: CO3D $\beta = 8.68$ $(6.08, 11.40)$ over 120 runs, Mip-NeRF 360 $\beta = 4.89$ $(2.20, 7.50)$ over 108, and RealEstate10K $\beta = 11.32$ $(5.23, 17.39)$ over 60.

\paragraph{Per-ordering medians.}
Table~\ref{tab:supp-bridge-per-ordering} reports per-ordering median coupling and median PSNR for both architectures. On SEVA, the orderings with the highest coupling also have the highest fidelity; on EscherNet the medians cluster within 0.04 units of coupling and 0.06 dB of PSNR across the four orderings.

\begin{table}[h]
\centering\small
\setlength{\tabcolsep}{3pt}
\begin{tabular}{@{}lrrrr@{}}
\toprule
& \multicolumn{2}{c}{SEVA} & \multicolumn{2}{c}{EscherNet} \\
\cmidrule(lr){2-3}\cmidrule(lr){4-5}
Ordering & med.\ $|\rho|$ & med.\ PSNR$\uparrow$ & med.\ $|\rho|$ & med.\ PSNR$\uparrow$ \\
\midrule
Default & 0.353 & 16.74 & 0.243 & 26.54 \\
Random & 0.145 & 12.30 & 0.236 & 26.51 \\
TSP & 0.247 & 15.94 & 0.207 & 26.57 \\
Cluster-TSP & 0.341 & 18.64 & 0.229 & 26.56 \\
\bottomrule
\end{tabular}
\caption{Per-ordering median within-run coupling and median PSNR ($n = 72$ runs per ordering on SEVA, $90$ on EscherNet).}
\label{tab:supp-bridge-per-ordering}
\end{table}

\begin{figure}[h]
\centering
\includegraphics[width=\linewidth]{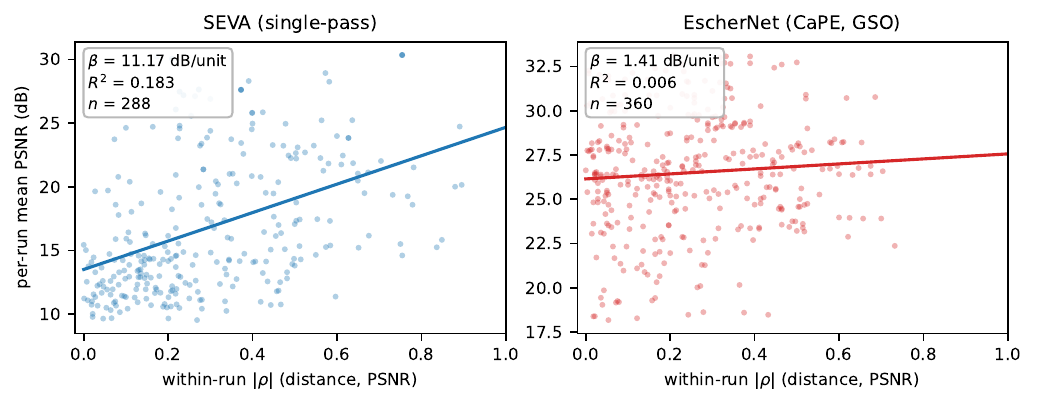}
\caption{Per-run mean PSNR against within-run coupling for SEVA (left) and EscherNet (right), with the fitted regressions. The steep SEVA fit and the flat EscherNet fit are the quantitative form of the ordering-leverage difference between the two families.}
\label{fig:supp-bridge}
\end{figure}

\paragraph{Within-group agreement.}
Within each scene and view-count group, the Spearman correlation across the four orderings between per-ordering coupling and per-ordering mean PSNR has median 0.79 on single-pass SEVA with 81\% of the 72 groups positive, against 0.00 and 46\% on EscherNet, and it weakens to 0.32 (57\% positive) under SEVA's anchor-frame protocol, consistent with the ordering spread collapsing there. Per dataset on SEVA, the medians are 0.80 on CO3D, 0.40 on Mip-NeRF 360, and 0.78 on RealEstate10K.

\paragraph{Single-image baseline.}
Zero-1-to-3-XL, with no ordering to vary, still shows the distance-fidelity relationship: over 929 frames, its Spearman correlations are $-0.42$ on CO3D and $-0.36$ on Google Scanned Objects. The relationship is a property of conditional view synthesis, and ordering leverage over it is what distinguishes the architectures.

\begin{figure}[h]
\centering
\includegraphics[width=\linewidth]{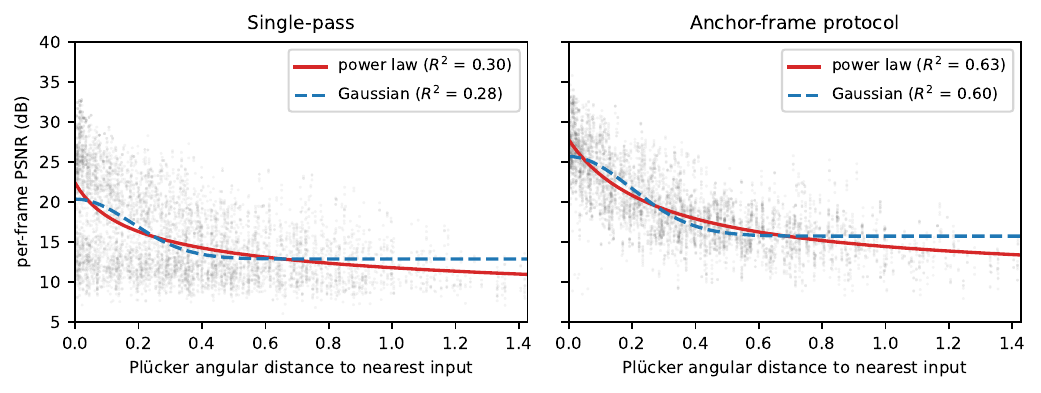}
\caption{Per-frame PSNR against Pl\"{u}cker angular distance to the nearest input view, pooled over all runs, with power-law and Gaussian fits per pipeline.}
\label{fig:supp-decay}
\end{figure}

\paragraph{Heavy-tailed decay.}
Pooled over runs, per-frame PSNR decays with Pl\"{u}cker angular distance with a heavy tail. A power-law fit of the form $y = a/(1+b\,d)^c + \text{offset}$ reaches $R^2$ 0.30 under single-pass and 0.63 under the anchor-frame protocol, against 0.28 and 0.60 for a Gaussian decay, and Zero-1-to-3-XL replicates the heavy-tailed signature on CO3D ($R^2$ 0.434 against 0.398, fitted exponent $c = 0.55$). Within single datasets both families fit weakly and the fitted parameters often reach their bounds, so the pooled fits describe the shape of the decay rather than a per-dataset law. Figure~\ref{fig:supp-decay} shows the pooled fits.

\section{Pose drift}\label{supp:drift}

\paragraph{Computation.}
For every generated frame, its PSNR is computed against the ground truth of every test camera in its scene and view-count split, with both images center-cropped to square and resized to $192 \times 192$. A frame drifts when its best match is a camera other than the requested one, by a margin of more than 0.5 dB; a stricter 1.0 dB margin is reported alongside. The sweep covers all 24 scenes, the four orderings, and the three view counts, 6,492 generated frames in all, with 1,623 frames per ordering.

\input{tables/supp/tab_drift_breakdown}

Table~\ref{tab:supp-drift} gives the full breakdown. The two margins give nearly identical fractions, so the measurement is not a threshold artifact. The zero Default fraction on RealEstate10K, whose ground-truth frames are the most similar-looking of any dataset, doubles as a specificity check: false matches would be easiest there, and none occur under the ordering that agrees with the capture geometry, while Random drifts on 94\% of the same frames.

\paragraph{Verified example.}
The treehill instance shown in the main paper's qualitative figure was verified by hand before the sweep: the Default generation for camera 128 scores 11.2 dB at its requested camera and 14.6 dB at camera 88, five test frames away, while the Cluster-TSP generation for the same target scores highest at its own camera.

\section{Reference-view interventions}\label{supp:interventions}

The main paper associates the sensitivity with camera-pose representations anchored to a designated reference view. An observational analysis and an intervention, both within SEVA, probe whether the reference anchoring contributes directly to the effect.

\paragraph{Which camera anchors the reference matters.}
Among the measured orderings, some pairs on the same scene and view count are cyclic rotations of each other: the same cycle of input views and target poses, entered at a different starting camera. A rotation changes which camera occupies the reference position and, because the context is an open sequence, the single pose transition at the boundary; the rest of the sequence geometry is unchanged. Five exact rotation pairs occur, all between Default and TSP on CO3D scenes, and their PSNR gaps range from 0.19 to 3.72 dB with a median of 0.71 dB. Five further pairs match under a rotation at 82 to 88\% of positions and show gaps up to 6.8 dB, but these also differ at the unmatched positions, so the exact pairs give the cleaner reading. Re-entering the same cycle at a different camera can move PSNR by up to 3.7 dB, which points at the reference position, although the boundary transition changes with the rotation, so the comparison does not perfectly isolate the reference choice.

\paragraph{Replacing the reference with a centroid.}
A preprocessing-level intervention replaces the reference camera with a centroid pose of the input cameras (mean translation; the closest orthogonal matrix to the mean rotation), with no weight change, and re-runs the full SEVA matrix. The outcome depends on what the centroid means geometrically per dataset. On the Mip-NeRF 360 spirals, where the centroid lies inside the spiral and the intervention is non-trivial, the regression slope drops from 4.89 to 3.00 (CI $0.74$ to $5.11$) and the within-group correlation drops from 0.40 to 0.30. On the CO3D orbits the centroid nearly coincides with the default reference and the intervention is a near no-op (8.68 to 8.14). On the RealEstate10K pans the centroid lies far from every camera, the re-expressed rays fall outside SEVA's training distribution, and absolute PSNR collapses to 10 to 12 dB, so the fit there is uninterpretable. The Mip-NeRF 360 attenuation is consistent with the reference anchoring being one component of the sensitivity; the evidence is partial, since the confidence interval overlaps the intact slope, and the intervention probes one component of the sequence conditioning.

\section{Downstream details}\label{supp:downstream}

\paragraph{Distillation setup.}
3D Gaussian Splatting (3DGS) reconstruction uses the gsplat trainer~\cite{ye2024gsplat} with the MCMC strategy~\cite{kheradmand20243dmcmc}, an initial Gaussian count of 100k and a maximum of 1M, trained 10,000 iterations per scene on a single A100 in about 20 minutes. The per-view loss is $L_i = 0.612\,L_1 + 0.215\,(1-\mathrm{SSIM}) + 0.173\,\mathrm{LPIPS}$; when per-view weighting is enabled, views are weighted by $w_i = a/(1+b\,d_i)^c$ with $b$ annealed from 0, where $d_i$ is the view's Pl\"{u}cker distance to its nearest input camera.

\paragraph{Paired tests.}
Paired $t$-tests are two-sided at $\alpha = 0.05$ across scenes within each dataset and view count. The three calibrated power-law weightings differ in how their parameters are fit: a fixed exponent, a fit to the single-pass decay, and a fit to the anchor-frame decay. Table~\ref{tab:supp-3dgs-contrasts} reports the Mip-NeRF 360 $P = 3$ contrasts across all three conditional metrics: the ordering contrast clears significance on all three, while every per-view weighting variant on top of Cluster-TSP is within seed noise.

\begin{table}[h]
\centering\small
\setlength{\tabcolsep}{2.5pt}
\begin{tabular}{@{}lccc@{}}
\toprule
Contrast & $\Delta$PSNR (dB) & $\Delta$SSIM & $\Delta$LPIPS \\
\midrule
Cluster-TSP $-$ Default & $+$1.28\,($p{=}$0.0045) & $+$0.031\,($p{<}$0.001) & $-$0.087\,($p{<}$0.001) \\
Power-law, fixed exponent & $+$0.01\,($p{=}$0.82) & 0.000\,($p{=}$0.75) & 0.000\,($p{=}$0.43) \\
Power-law, single-pass fit & $+$0.02\,($p{=}$0.72) & 0.000\,($p{=}$0.73) & $+$0.004\,($p{=}$0.26) \\
Power-law, anchor-frame fit & $+$0.04\,($p{=}$0.44) & $+$0.001\,($p{=}$0.41) & 0.000\,($p{=}$0.88) \\
\bottomrule
\end{tabular}
\caption{Paired contrasts on Mip-NeRF 360 at $P = 3$ ($n = 8$ scenes). The power-law rows compare each weighting against uniform weighting, both on top of Cluster-TSP.}
\label{tab:supp-3dgs-contrasts}
\end{table}

\paragraph{Per-scene deltas.}
At Mip-NeRF 360 $P = 3$, the Cluster-TSP-minus-Default PSNR delta is positive on all eight scenes: bicycle $+1.35$, flowers $+2.78$, stump $+1.63$, treehill $+2.04$, bonsai $+0.26$, counter $+1.16$, kitchen $+0.47$, room $+0.45$ dB.

\paragraph{Upstream distributional metrics.}
Table~\ref{tab:upstream-fid-kid} reports upstream FID and KID for every ordering, dataset, and view count. The per-cell FID spread across orderings is 0.7 to 2.7 units against absolute values of 28 to 82, roughly 1 to 4\% in relative terms, and the Cluster-TSP-versus-Default FID delta has no consistent sign across the nine cells. Conditional fidelity moves by an order of magnitude more in relative units. This is the upstream half of the conditional-distributional disagreement that the main paper analyzes; the downstream half, where FID drops by 22 points after aggregation, is in the main paper's downstream table.

\input{tables/supp/table_upstream_fid_kid}

\paragraph{Weighting ablation.}
A preliminary three-scene CO3D comparison of Uniform, Gaussian, and Power-law per-view weightings under both orderings shows weighting choice matters within $\pm 0.1$ dB under either ordering, with Gaussian not beating Uniform on top of Cluster-TSP (Table~\ref{tab:weighting-ablation-preliminary}). Together with the calibrated power-law null above, per-view weighting cannot substitute for the ordering.

\input{tables/supp/table_weighting_ablation_preliminary}

\section{The anchor-frame protocol}\label{supp:anchor}

SEVA's published recipe offers a two-pass protocol that synthesizes auxiliary anchor views before the main pass, from per-scene priors: scene bounds at the 5th and 95th percentiles of train-camera positions along the look direction, a trajectory family per scene, and 18 anchor frames from the released spiral-path generator. Because these priors are not part of the Set-NVS task and are unavailable for in-the-wild captures, the protocol is reported as a reference upper bound.

Under the anchor-frame protocol, the PSNR spread across the four orderings collapses to at most 0.4 dB in every dataset and view count except one (Table~\ref{tab:supp-anchor-psnr}); the exception is RealEstate10K at $P = 3$, where Random stays 3.2 dB below the other three orderings. The within-group coupling agreement drops from 0.79 to 0.32 (Section~\ref{supp:analysis}). Under this protocol the ordering sensitivity therefore largely collapses, which is consistent with the generated anchors reducing the model's dependence on the ordering of the original context, at the cost of consuming scene information the task does not provide.

\input{tables/supp/tab_anchor_psnr}

\section{Additional qualitative results}\label{supp:qualitative}

\begin{figure}[h]
\centering
\includegraphics[width=\linewidth]{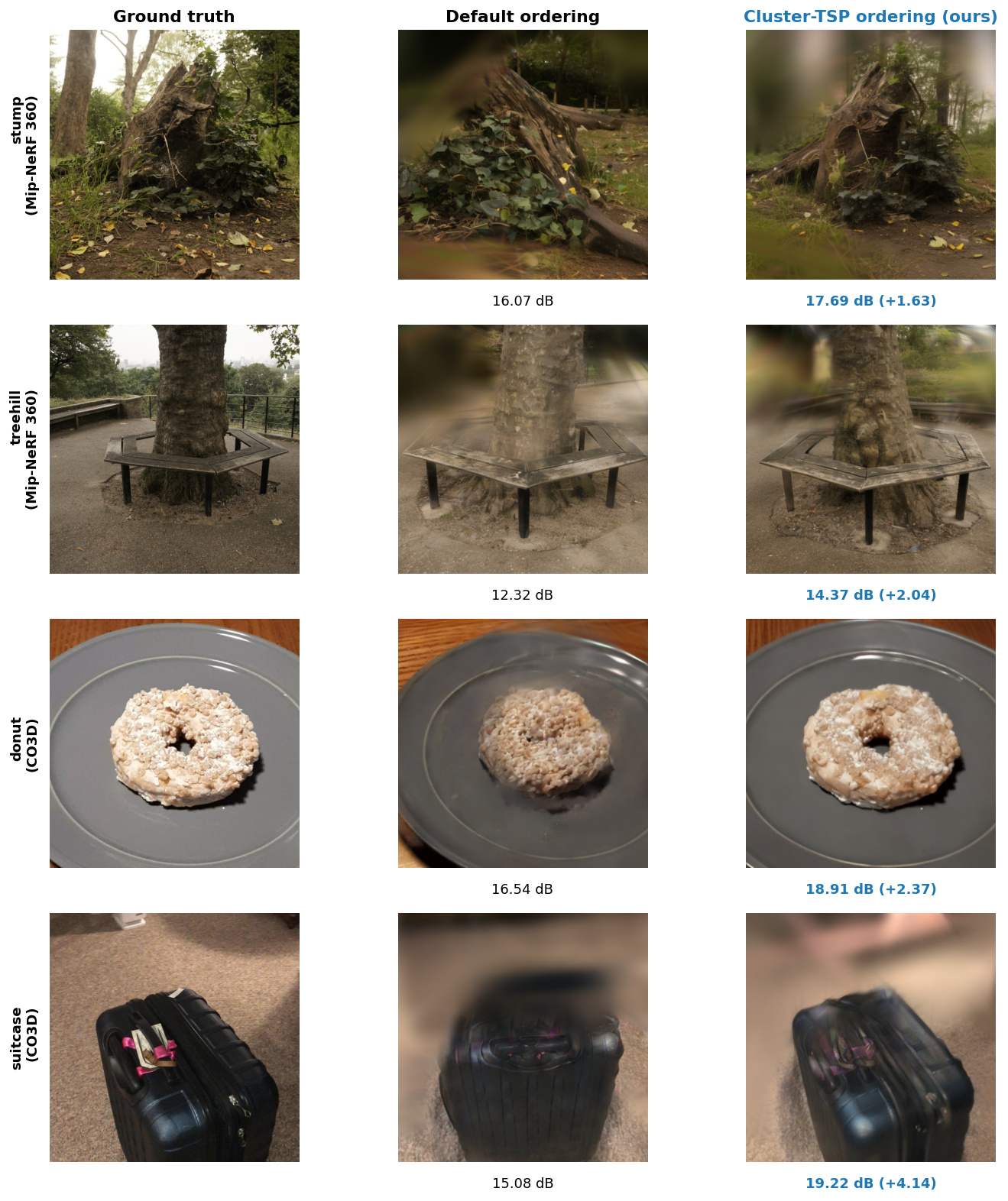}
\caption{Additional 3DGS reconstructions at $P = 3$ under Default and Cluster-TSP, four scenes from two datasets.}
\label{fig:supp-qualitative}
\end{figure}

Figure~\ref{fig:supp-qualitative} shows additional 3DGS reconstructions at $P = 3$ under Default and Cluster-TSP with uniform weighting, on four scenes from two datasets. Default reconstructions show floaters and blurred geometry on backgrounds and thin structures; Cluster-TSP collapses these to cleaner geometry, with the largest visible gains on scenes with high parallax and thin structures.

\section{Reproducibility}\label{supp:repro}

\paragraph{Run specification.}
Every run is specified by its scene, view count, ordering, and stored permutation, so each run is exactly reproducible from the splits and the permutation records, and every table and figure is produced by scripts from the per-frame metric records.

\paragraph{Checkpoints and datasets.}
All five model checkpoints are public releases (Section~\ref{supp:details}). Datasets are public: Mip-NeRF 360 (9 scenes), CO3D (10 orbits), RealEstate10K (5 pans), and Google Scanned Objects (30 test objects). Splits follow ReconFusion~\cite{wu2024reconfusion}, with input views selected by K-means over camera centers.

\paragraph{Seeds and statistics.}
SEVA inference uses fixed seed 23 for every run. Bootstrap confidence intervals use 2,000 percentile resamples at seed 23. The seed-noise floor is $\sigma_{\text{seed}} = 0.172$ dB from a three-seed study across guidance scales, giving a detection threshold of about $3\sigma = 0.5$ dB for headline claims at $n = 8$. Paired $t$-tests are two-sided at $\alpha = 0.05$. Spearman correlations are computed on raw per-frame and per-run records with no smoothing.

\paragraph{Software and hardware.}
PyTorch for all model inference; gsplat for distillation; NumPy, SciPy, scikit-learn, and statsmodels for analysis; clean-fid for FID and KID; the released MEt3R implementation; LPIPS with the AlexNet backbone. SEVA inference and 3DGS training run on single A100 GPUs, at roughly 1 to 2 minutes per run and 20 minutes per distilled scene respectively.

\paragraph{Negative results.}
Reported in full: the per-view weighting null on top of Cluster-TSP, the TSP-variant degradations, the CO3D downstream contrast not reaching significance at $P = 3$ and reversing within noise at $P \geq 6$, and the RealEstate10K loss under Cluster-TSP.

\paragraph{Documented limitations.}
The cross-architecture comparison varies architecture, training data, and scale together, so it replicates a predicted pattern rather than isolating a mechanism. The centroid intervention corroborates the reference-anchoring account on Mip-NeRF 360 only, is degenerate on orbits, and is out of distribution on pans. The sensitive family has two members, and DFoT does not rank orderings as SEVA does.

%% file: tables/supp/cfg_calibration_table.tex
\begin{table}[h]
\centering\small
\setlength{\tabcolsep}{3pt}
\begin{tabular}{@{}llcccc@{}}
\toprule
Dataset & Scene & $P$ & $\Delta$PSNR (dB) & $\Delta$SSIM & $\Delta$LPIPS \\
\midrule
CO3D & apple & 3 & $+$2.69 & $+$0.172 & $-$0.138 \\
CO3D & apple & 6 & $+$2.97 & $+$0.169 & $-$0.155 \\
CO3D & apple & 9 & $+$2.76 & $+$0.156 & $-$0.153 \\
RealEstate10K & 000c3ab18999 & 3 & $+$0.50 & $+$0.021 & $-$0.022 \\
RealEstate10K & 000c3ab18999 & 6 & $+$1.41 & $+$0.040 & $-$0.053 \\
RealEstate10K & 000c3ab18999 & 9 & $+$2.23 & $+$0.051 & $-$0.066 \\
\bottomrule
\end{tabular}
\caption{CFG calibration: per-run metric shift from guidance scale 4 to SEVA's published default of 2, Default ordering.}
\label{tab:cfg-calibration}
\end{table}

%% file: tables/supp/table_tsp_ablation.tex
\begin{table}[h]
\centering\small
\setlength{\tabcolsep}{3.5pt}
\begin{tabular}{@{}lrrrrrr@{}}
\toprule
Dataset & $n$ & TSP & TSP-Cond & TSP-Cycle & $\Delta$Cond & $\Delta$Cycle \\
\midrule
Mip-NeRF 360 & 27 & 13.62 & 12.60 & 12.21 & $-$1.03$^{**}$ & $-$1.42$^{***}$ \\
CO3D & 30 & 17.78 & 16.59 & 16.12 & $-$1.19 & $-$1.66 \\
RealEstate10K & 15 & 24.70 & 23.41 & 21.22 & $-$1.29$^{*}$ & $-$3.48$^{*}$ \\
\midrule
Global & 72 & 17.66 & 16.51 & 15.71 & \textbf{\boldmath$-$1.15}$^{***}$ & \textbf{\boldmath$-$1.95}$^{***}$ \\
\bottomrule
\end{tabular}
\caption{TSP variants on single-pass SEVA, mean PSNR pooled across $P \in \{3, 6, 9\}$; $n$ counts scene and view-count groups. Significance of $\Delta$ against unconstrained TSP by paired $t$-test: * $p < 0.05$, ** $p < 0.01$, *** $p < 0.001$.}
\label{tab:tsp-ablation}
\end{table}

%% file: tables/supp/tab_perp_psnr.tex
\begin{table}[h]
\centering
\small
\setlength{\tabcolsep}{4pt}
\begin{tabular}{@{}lccccccccc@{}}
\toprule
 & \multicolumn{3}{c}{Mip-NeRF 360} & \multicolumn{3}{c}{CO3D} & \multicolumn{3}{c}{RealEstate10K} \\
\cmidrule(lr){2-4}\cmidrule(lr){5-7}\cmidrule(lr){8-10}
Ordering & $P{=}$3 & 6 & 9 & 3 & 6 & 9 & 3 & 6 & 9 \\
\midrule
Default & 12.1 & 12.1 & 12.5 & 16.9 & 20.0 & 20.8 & \textbf{25.2} & \textbf{26.8} & \textbf{27.1} \\
Random & 11.4 & 11.4 & 11.3 & 12.5 & 13.1 & 13.3 & 14.1 & 12.2 & 14.1 \\
TSP & 13.2 & 14.1 & 13.6 & 16.3 & 18.1 & 19.0 & 23.8 & 25.2 & 25.1 \\
Cluster-TSP & \textbf{13.9} & \textbf{15.5} & \textbf{15.0} & \textbf{18.4} & \textbf{20.0} & \textbf{21.0} & 22.8 & 26.5 & 27.1 \\
\bottomrule
\end{tabular}
\caption{Mean PSNR of SEVA under the four orderings, per dataset and view count, averaged over scenes. Bold marks the best ordering per column.}
\label{tab:supp-perp-psnr}
\end{table}

%% file: tables/supp/tab_perp_ssim.tex
\begin{table}[h]
\centering
\small
\setlength{\tabcolsep}{4pt}
\begin{tabular}{@{}lccccccccc@{}}
\toprule
 & \multicolumn{3}{c}{Mip-NeRF 360} & \multicolumn{3}{c}{CO3D} & \multicolumn{3}{c}{RealEstate10K} \\
\cmidrule(lr){2-4}\cmidrule(lr){5-7}\cmidrule(lr){8-10}
Ordering & $P{=}$3 & 6 & 9 & 3 & 6 & 9 & 3 & 6 & 9 \\
\midrule
Default & 0.231 & 0.218 & 0.222 & 0.493 & 0.556 & 0.573 & \textbf{0.854} & \textbf{0.869} & 0.867 \\
Random & 0.204 & 0.188 & 0.178 & 0.378 & 0.377 & 0.375 & 0.577 & 0.520 & 0.562 \\
TSP & 0.260 & 0.274 & 0.252 & 0.470 & 0.497 & 0.512 & 0.813 & 0.820 & 0.806 \\
Cluster-TSP & \textbf{0.283} & \textbf{0.328} & \textbf{0.300} & \textbf{0.525} & \textbf{0.559} & \textbf{0.587} & 0.793 & \textbf{0.869} & \textbf{0.868} \\
\bottomrule
\end{tabular}
\caption{Mean SSIM of SEVA under the four orderings, per dataset and view count, averaged over scenes. Bold marks the best ordering per column.}
\label{tab:supp-perp-ssim}
\end{table}

%% file: tables/supp/tab_perp_lpips.tex
\begin{table}[h]
\centering
\small
\setlength{\tabcolsep}{4pt}
\begin{tabular}{@{}lccccccccc@{}}
\toprule
 & \multicolumn{3}{c}{Mip-NeRF 360} & \multicolumn{3}{c}{CO3D} & \multicolumn{3}{c}{RealEstate10K} \\
\cmidrule(lr){2-4}\cmidrule(lr){5-7}\cmidrule(lr){8-10}
Ordering & $P{=}$3 & 6 & 9 & 3 & 6 & 9 & 3 & 6 & 9 \\
\midrule
Default & 0.586 & 0.582 & 0.560 & 0.435 & 0.349 & 0.334 & \textbf{0.105} & \textbf{0.107} & \textbf{0.115} \\
Random & 0.631 & 0.630 & 0.628 & 0.609 & 0.596 & 0.586 & 0.468 & 0.572 & 0.496 \\
TSP & 0.517 & 0.475 & 0.497 & 0.470 & 0.420 & 0.400 & 0.138 & 0.139 & 0.161 \\
Cluster-TSP & \textbf{0.470} & \textbf{0.388} & \textbf{0.429} & \textbf{0.376} & \textbf{0.335} & \textbf{0.311} & 0.183 & 0.114 & 0.116 \\
\bottomrule
\end{tabular}
\caption{Mean LPIPS of SEVA under the four orderings, per dataset and view count, averaged over scenes. Bold marks the best ordering per column.}
\label{tab:supp-perp-lpips}
\end{table}

%% file: tables/supp/tab_supp_dfot.tex
\begin{table}[h]
\centering
\small
\setlength{\tabcolsep}{3.5pt}
\begin{tabular}{@{}lcccccc@{}}
\toprule
 & \multicolumn{3}{c}{$P{=}$3} & \multicolumn{3}{c}{$P{=}$6} \\
\cmidrule(lr){2-4}\cmidrule(lr){5-7}
Ordering & PSNR$\uparrow$ & SSIM$\uparrow$ & LPIPS$\downarrow$ & PSNR$\uparrow$ & SSIM$\uparrow$ & LPIPS$\downarrow$ \\
\midrule
Default & 12.55 & 0.429 & 0.478 & 14.61 & 0.497 & 0.391 \\
Random & \textbf{15.21} & \textbf{0.506} & \textbf{0.328} & \textbf{17.14} & \textbf{0.567} & \textbf{0.279} \\
TSP & 14.37 & 0.492 & 0.415 & 16.10 & 0.564 & 0.329 \\
Cluster-TSP & 11.59 & 0.389 & 0.517 & 15.84 & 0.555 & 0.326 \\
\bottomrule
\end{tabular}
\caption{DFoT under the four orderings on the five RealEstate10K scenes: mean PSNR, SSIM, and LPIPS per view count, averaged over scenes. Bold marks the best ordering per column.}
\label{tab:supp-dfot}
\end{table}

%% file: tables/supp/tab_supp_eschernet.tex
\begin{table}[h]
\centering
\small
\setlength{\tabcolsep}{2.5pt}
\begin{tabular}{@{}lccccccccc@{}}
\toprule
 & \multicolumn{3}{c}{$P{=}$3} & \multicolumn{3}{c}{$P{=}$5} & \multicolumn{3}{c}{$P{=}$10} \\
\cmidrule(lr){2-4}\cmidrule(lr){5-7}\cmidrule(lr){8-10}
Ordering & PSNR$\uparrow$ & SSIM$\uparrow$ & LPIPS$\downarrow$ & PSNR$\uparrow$ & SSIM$\uparrow$ & LPIPS$\downarrow$ & PSNR$\uparrow$ & SSIM$\uparrow$ & LPIPS$\downarrow$ \\
\midrule
Default & 25.21 & \textbf{0.927} & \textbf{0.045} & 26.57 & \textbf{0.937} & \textbf{0.036} & 27.73 & 0.946 & \textbf{0.030} \\
Random & 25.21 & \textbf{0.927} & \textbf{0.045} & 26.59 & \textbf{0.937} & \textbf{0.036} & 27.74 & 0.946 & \textbf{0.030} \\
TSP & \textbf{25.22} & \textbf{0.927} & \textbf{0.045} & \textbf{26.60} & \textbf{0.937} & \textbf{0.036} & 27.75 & 0.946 & \textbf{0.030} \\
Cluster-TSP & 25.14 & \textbf{0.927} & \textbf{0.045} & 26.57 & \textbf{0.937} & 0.037 & \textbf{27.76} & \textbf{0.947} & \textbf{0.030} \\
\bottomrule
\end{tabular}
\caption{EscherNet under the four orderings on the 30 Google Scanned Objects: mean PSNR, SSIM, and LPIPS per view count, averaged over scenes. Bold marks the best ordering per column.}
\label{tab:supp-eschernet}
\end{table}

%% file: tables/supp/tab_supp_mvgm.tex
\begin{table}[h]
\centering
\small
\setlength{\tabcolsep}{3pt}
\begin{tabular}{@{}lccccccccc@{}}
\toprule
 & \multicolumn{3}{c}{Mip-NeRF 360} & \multicolumn{3}{c}{CO3D} & \multicolumn{3}{c}{RealEstate10K} \\
\cmidrule(lr){2-4}\cmidrule(lr){5-7}\cmidrule(lr){8-10}
Ordering & PSNR$\uparrow$ & SSIM$\uparrow$ & LPIPS$\downarrow$ & PSNR$\uparrow$ & SSIM$\uparrow$ & LPIPS$\downarrow$ & PSNR$\uparrow$ & SSIM$\uparrow$ & LPIPS$\downarrow$ \\
\midrule
Default & 15.99 & 0.315 & \textbf{0.368} & 19.34 & 0.579 & 0.307 & 24.08 & 0.812 & 0.096 \\
Random & \textbf{16.04} & \textbf{0.316} & \textbf{0.368} & \textbf{19.41} & \textbf{0.582} & \textbf{0.305} & 24.10 & \textbf{0.814} & \textbf{0.094} \\
TSP & 16.02 & 0.314 & 0.370 & 19.23 & 0.577 & 0.313 & \textbf{24.13} & 0.813 & 0.095 \\
Cluster-TSP & 15.94 & 0.314 & 0.370 & 19.18 & 0.576 & 0.314 & 24.08 & 0.811 & 0.097 \\
\bottomrule
\end{tabular}
\caption{MVGenMaster under the four orderings: mean PSNR, SSIM, and LPIPS per dataset, averaged over scenes and view counts, same splits and stored permutations as SEVA. Bold marks the best ordering per column.}
\label{tab:supp-mvgm}
\end{table}

%% file: tables/supp/tab_supp_lvsm.tex
\begin{table}[h]
\centering
\small
\setlength{\tabcolsep}{3pt}
\begin{tabular}{@{}lccccccccc@{}}
\toprule
 & \multicolumn{3}{c}{Mip-NeRF 360} & \multicolumn{3}{c}{CO3D} & \multicolumn{3}{c}{RealEstate10K} \\
\cmidrule(lr){2-4}\cmidrule(lr){5-7}\cmidrule(lr){8-10}
Ordering & PSNR$\uparrow$ & SSIM$\uparrow$ & LPIPS$\downarrow$ & PSNR$\uparrow$ & SSIM$\uparrow$ & LPIPS$\downarrow$ & PSNR$\uparrow$ & SSIM$\uparrow$ & LPIPS$\downarrow$ \\
\midrule
Default & \textbf{14.73} & \textbf{0.267} & \textbf{0.695} & \textbf{16.51} & \textbf{0.452} & \textbf{0.542} & \textbf{28.89} & \textbf{0.932} & \textbf{0.042} \\
Random & \textbf{14.73} & \textbf{0.267} & \textbf{0.695} & \textbf{16.51} & \textbf{0.452} & \textbf{0.542} & \textbf{28.89} & \textbf{0.932} & \textbf{0.042} \\
TSP & \textbf{14.73} & \textbf{0.267} & \textbf{0.695} & \textbf{16.51} & \textbf{0.452} & \textbf{0.542} & \textbf{28.89} & \textbf{0.932} & \textbf{0.042} \\
Cluster-TSP & \textbf{14.73} & \textbf{0.267} & \textbf{0.695} & \textbf{16.51} & \textbf{0.452} & \textbf{0.542} & \textbf{28.89} & \textbf{0.932} & \textbf{0.042} \\
\bottomrule
\end{tabular}
\caption{LVSM under the four orderings: mean PSNR, SSIM, and LPIPS per dataset, averaged over scenes and view counts, same splits and stored permutations as SEVA. Bold marks the best ordering per column.}
\label{tab:supp-lvsm}
\end{table}

%% file: tables/supp/tab_drift_breakdown.tex
\begin{table}[h]
\centering
\small
\setlength{\tabcolsep}{3.5pt}
\begin{tabular}{@{}llcccc@{}}
\toprule
Dataset & $P$ & Default & Random & TSP & Cluster-TSP \\
\midrule
Mip-NeRF 360 & 3 & 77 / 74 & 92 / 88 & 52 / 46 & 31 / 27 \\
Mip-NeRF 360 & 6 & 84 / 82 & 97 / 97 & 50 / 49 & 20 / 19 \\
Mip-NeRF 360 & 9 & 81 / 80 & 98 / 98 & 61 / 60 & 40 / 40 \\
Mip-NeRF 360 & all & 80 / 79 & 96 / 94 & 54 / 52 & 30 / 29 \\
\addlinespace[2pt]
CO3D & 3 & 38 / 37 & 95 / 95 & 50 / 50 & 18 / 18 \\
CO3D & 6 & 24 / 22 & 92 / 92 & 51 / 50 & 18 / 17 \\
CO3D & 9 & 24 / 23 & 91 / 91 & 46 / 46 & 16 / 16 \\
CO3D & all & 29 / 28 & 93 / 93 & 49 / 49 & 17 / 17 \\
\addlinespace[2pt]
RealEstate10K & 3 & 0 / 0 & 91 / 91 & 15 / 15 & 25 / 25 \\
RealEstate10K & 6 & 0 / 0 & 100 / 100 & 16 / 16 & 4 / 4 \\
RealEstate10K & 9 & 0 / 0 & 91 / 91 & 18 / 18 & 0 / 0 \\
RealEstate10K & all & 0 / 0 & 94 / 94 & 16 / 16 & 10 / 10 \\
\addlinespace[2pt]
All & all & 49 / 48 & 94 / 93 & 48 / 47 & 22 / 22 \\
\bottomrule
\end{tabular}
\caption{Pose-drift fractions (\%) per ordering, dataset, and view count, at the 0.5 dB margin / the stricter 1.0 dB margin. The two margins give nearly identical fractions throughout.}
\label{tab:supp-drift}
\end{table}

%% file: tables/supp/table_upstream_fid_kid.tex
\begin{table}[t]
\centering\small
\begin{tabular}{@{}llcccccccc@{}}
\toprule
 & & \multicolumn{2}{c}{Default} & \multicolumn{2}{c}{Random} & \multicolumn{2}{c}{TSP} & \multicolumn{2}{c}{Cluster-TSP} \\
\cmidrule(lr){3-4} \cmidrule(lr){5-6} \cmidrule(lr){7-8} \cmidrule(lr){9-10}
Dataset & $P$ & FID$\downarrow$ & KID$\downarrow$ & FID$\downarrow$ & KID$\downarrow$ & FID$\downarrow$ & KID$\downarrow$ & FID$\downarrow$ & KID$\downarrow$ \\
\midrule
Mip-NeRF 360 & 3 & 79.5 & 0.004 & 81.7 & 0.004 & 82.2 & 0.004 & 80.4 & 0.005 \\
Mip-NeRF 360 & 6 & 70.3 & 0.001 & 71.2 & 0.002 & 72.5 & 0.002 & 70.0 & 0.001 \\
Mip-NeRF 360 & 9 & 62.7 & 0.000 & 63.2 & 0.000 & 62.1 & 0.000 & 63.0 & 0.001 \\
\midrule
CO3D & 3 & 72.0 & 0.005 & 71.6 & 0.005 & 71.7 & 0.005 & 71.1 & 0.005 \\
CO3D & 6 & 60.0 & 0.003 & 61.0 & 0.003 & 60.1 & 0.004 & 60.8 & 0.003 \\
CO3D & 9 & 57.8 & 0.003 & 57.4 & 0.002 & 58.0 & 0.003 & 57.0 & 0.003 \\
\midrule
RealEstate10K & 3 & 29.8 & $-$0.006 & 30.3 & $-$0.006 & 29.6 & $-$0.006 & 29.7 & $-$0.006 \\
RealEstate10K & 6 & 29.5 & $-$0.005 & 28.8 & $-$0.005 & 28.4 & $-$0.005 & 29.5 & $-$0.005 \\
RealEstate10K & 9 & 35.5 & $-$0.002 & 34.4 & $-$0.002 & 36.0 & $-$0.002 & 35.3 & $-$0.003 \\
\bottomrule
\end{tabular}
\caption{Upstream FID and KID of single-pass SEVA outputs across the four orderings, computed against the same $576 \times 576$ ground-truth crops as the conditional metrics.}
\label{tab:upstream-fid-kid}
\end{table}

%% file: tables/supp/table_weighting_ablation_preliminary.tex
\begin{table}[h]
\centering\small
\setlength{\tabcolsep}{3pt}
\begin{tabular}{@{}llcccccc@{}}
\toprule
Ordering & Weighting & PSNR$\uparrow$ & $\Delta$PSNR (dB) & SSIM$\uparrow$ & $\Delta$SSIM & LPIPS$\downarrow$ & $\Delta$LPIPS \\
\midrule
Default & Uniform & 19.60 & & 0.673 & & 0.366 & \\
Default & Gaussian & 19.61 & $+$0.01 & 0.674 & $+$0.001 & 0.369 & $+$0.003 \\
Default & Power-law & 19.56 & $-$0.04 & 0.674 & $+$0.001 & 0.368 & $+$0.002 \\
\midrule
Cluster-TSP & Uniform & 20.04 & $+$0.44 & 0.679 & $+$0.006 & 0.340 & $-$0.025 \\
Cluster-TSP & Gaussian & 19.96 & $+$0.36 & 0.676 & $+$0.003 & 0.342 & $-$0.023 \\
Cluster-TSP & Power-law & 19.98 & $+$0.38 & 0.675 & $+$0.002 & 0.342 & $-$0.023 \\
\bottomrule
\end{tabular}
\caption{Preliminary per-view weighting ablation on three CO3D scenes (apple, donut, teddybear) at $P = 3$; $\Delta$ columns are relative to Default with Uniform weighting. Values are gsplat trainer validation metrics, so absolute numbers are not comparable to the main paper's downstream table; the within-experiment contrasts are the informative quantity.}
\label{tab:weighting-ablation-preliminary}
\end{table}

%% file: tables/supp/tab_anchor_psnr.tex
\begin{table}[h]
\centering
\small
\setlength{\tabcolsep}{4pt}
\begin{tabular}{@{}llcccc@{}}
\toprule
Dataset & $P$ & Default & Random & TSP & Cluster-TSP \\
\midrule
Mip-NeRF 360 & 3 & \textbf{15.15} & 15.09 & 14.72 & 14.78 \\
Mip-NeRF 360 & 6 & 16.74 & \textbf{16.82} & 16.66 & 16.74 \\
Mip-NeRF 360 & 9 & 17.63 & 17.67 & 17.63 & \textbf{17.76} \\
\midrule
CO3D & 3 & \textbf{20.10} & 19.96 & 19.84 & 19.81 \\
CO3D & 6 & \textbf{22.65} & 22.56 & 22.56 & 22.40 \\
CO3D & 9 & \textbf{24.07} & 23.72 & 23.96 & 23.92 \\
\midrule
RealEstate10K & 3 & 24.89 & 21.79 & 24.91 & \textbf{25.03} \\
RealEstate10K & 6 & 27.70 & \textbf{27.97} & 27.74 & 27.80 \\
RealEstate10K & 9 & 28.09 & 28.03 & 27.95 & \textbf{28.12} \\
\bottomrule
\end{tabular}
\caption{Anchor-frame protocol PSNR across the four orderings, per dataset and view count, averaged over scenes. Bold marks the best ordering per row.}
\label{tab:supp-anchor-psnr}
\end{table}